\documentclass[letterpaper]{article} 
\usepackage[preprint]{aaai2027}  
\usepackage[hyphens]{url}  
\usepackage{graphicx} 
\usepackage{natbib}  
\usepackage{caption} 
\usepackage{amsmath}
\usepackage{amssymb}
\usepackage{amsfonts}
\usepackage{bm}
\usepackage{booktabs}
\usepackage{xcolor}

\newcommand{\dgma}{DGMA}
\newcommand{\agree}{\textsc{agree}}
\newcommand{\disagree}{\textsc{disagree}}
\newcommand{\bothfail}{\textsc{both-fail}}
\newcommand{\vf}{v_f}
\newcommand{\vt}{v_t}
\newcommand{\vs}{v_s}

\newcommand{\best}[1]{\textbf{#1}}

\title{A Second Opinion for Memory: Label-Free Error Stratification\\and Selective Repair for Long-Term Conversational Agents}

\author{
    Xiaotang Shang, Hongbo Wang\corresponding, Yuanhao Li, Ping Wang
}
\affiliations{
    State Key Laboratory of Networking and Switching Technology\\
    Beijing University of Posts and Telecommunications, Beijing 100876, China\\
    xiaotangshang@bupt.edu.cn, hbwang@bupt.edu.cn, yuanhao.li@uq.net.au, wangping0831@bupt.edu.cn
}

\begin{document}

\maketitle

\begin{abstract}
Long-term conversational agents answer from external memory through a single retrieve-and-generate pass that can fail silently. On LoCoMo, a structured-memory baseline matching full-context accuracy still answers over a quarter of questions incorrectly, while common introspective signals do not distinguish errors from successes. We present \dgma{}, Decorrelation-Gated Memory Access, a selective repair layer built on a simple criterion: a label-free check is informative only when its outcome differs between right and wrong answers. \dgma{} reads one frozen store through structured facts, dialogue windows, and whole sessions, representations with different failure modes. Agreement between the two most decorrelated readings stratifies LoCoMo error from 14.5\% under agreement to 70.9\% under joint failure. \dgma{} locks agreed answers and applies verified rescue, arbitration, or retry to the rest, without training or memory writes. Without label-informed trigger selection, \dgma{} raises LoCoMo from 72.6 to 80.3 at 22.6k tokens per question: $+1.8$ from reader stabilization and $+5.9$ from the gated layer. After label-informed pruning, it reaches 80.5 at 15.5k tokens, below the estimated 20k full-context cost, exceeds published results under the same protocol, and transfers unchanged to LongMemEval for a 5.8-point gain. The layer also improves six other memory readers with unchanged constants. In contrast, all tested label-free memory-editing operators lose 3.5--3.9 points at full scale because added content displaces useful retrieved facts. These results locate safe label-free adaptation in how memory is read, not in what it stores.
\end{abstract}


\section{Introduction}

Conversational agents that serve a user across weeks or months rely on an external memory system that stores dialogue and answers questions from it. Research has concentrated on ever more sophisticated storage \citep{packer2023memgpt,chhikara2025mem0,rasmussen2025zep,xu2025amem}, while answering has barely moved: one retrieval feeds one generation, and its output is the answer. That step fails \emph{silently}: when retrieval misses a fact or extraction drops a detail, the reader signals no difficulty and may confidently supply a date when asked where an event occurred. On LoCoMo \citep{maharana2024locomo}, a structured-memory baseline matching full-context accuracy still answers over a quarter of questions incorrectly, with wrong answers looking exactly like right ones (cf.\ \citealp{chen2025halumem}).

Deployment provides no labels, so repair rests on a label-free signal that locates errors cheaply, a need sharpened by risk asymmetry: breaking a correct answer costs more than fixing a wrong one gains. Both likely sources of that signal are empty. Model introspection carries none: across every audited signal, errors resemble successes, a verdict shared by reasoning studies \citep{huang2024selfcorrect,kamoi2024selfcorrection}. Stored-memory editing fails differently: every tested label-free edit lost 3.5 to 3.9 points at full scale, added material, however correct, displacing the facts that answered questions; Section~\ref{sec:analysis} shows why answer-local checks cannot see that cost.

Useful checks have one defining property: a label-free predicate informs about an answer exactly when its outcome differs between right and wrong answers. \emph{Decorrelated} failure modes supply that difference; model self-agreement, which uses the same reading twice, supplies none in our audits. Memory pipelines already read a frozen store as structured facts, raw dialogue windows, and whole sessions---representations that err differently by construction. A second reading is therefore a second opinion, and agreement on a wrong answer requires both to fail in the same direction. On LoCoMo the resulting stratification is sharp, 14.5\% error under agreement against 70.9\% under joint failure. Our system, Decorrelation-Gated Memory Access (\dgma{}), spends this signal by locking agreement and directing repair at the rest, through rescue, arbitration, and escalation, with every action gated by a check that must hold afterwards; it is neither self-evolving memory, learning never entering the store, nor introspective self-correction, its signals never coming from the generation pass.

Without label-informed trigger selection, \dgma{} raises LoCoMo from 72.6 to 80.3 ($+1.8$ from reader stabilization and $+5.9$ from the gated layer). After label-informed pruning, it reaches 80.5, exceeds published results under the same protocol below the estimated full-context cost, and transfers unchanged to LongMemEval for $+5.8$. Our contributions are threefold.

\begin{itemize}
\item An audited criterion for label-free reliability in memory QA: eleven audited signals put every introspective one at $\Lambda\approx 1$, too flat to license repair, while decorrelated readings of one frozen store manufacture the separation ($\Lambda=0.43$).
\item \dgma{}, which instantiates the criterion by gating repair on a check that must hold afterwards, yielding preserve, rescue, arbitrate, and escalate; it improves two benchmarks without answer-time labels, training, or storage writes and installs at identical constants on six other readers.
\item A measured boundary: every tested label-free editing operator is locally profitable yet harms accuracy at scale through retrieval dilution, relocating label-free self-improvement from storage to reading.
\end{itemize}


\section{Related Work}

\paragraph{Conversational memory systems, a construction lineage.}
Long-term memory for dialogue agents has evolved from retrieving raw history \citep{xu2021goldfish} to sophisticated \emph{storage} through OS-style hierarchies \citep{packer2023memgpt,kang2025memoryos,li2025memos}, temporal knowledge graphs \citep{rasmussen2025zep,jimenez2025hipporag}, agentic write policies \citep{chhikara2025mem0,xu2025amem}, event-centric units \citep{zhou2025emem}, and multimodal scope \citep{wang2025mirix}. Answering remains one unassessed retrieve-and-generate pass, and benchmarks co-evolved \citep{maharana2024locomo,wu2024longmemeval}. Existing verification is off-path and covers write-time provenance and update-time transition checks \citep{joshi2026eywa,yang2026trustmem}, retrieval sufficiency \citep{wang2026mgretrieval}, refusal of unanswerable questions \citep{gadzhiev2026synthius,shu2026remem}, and hallucination benchmarking \citep{chen2025halumem}. The nearest answer-time work scores retrieval utility \citep{tan2025rmm}, detects retrieval absence \citep{liu2026simplemem}, drives retries from evidence-gap diagnosis \citep{li2026evimem}, or resolves conflicting temporal state before answering \citep{shi2026atma}. EvolveMem \citep{liu2026evolvemem} gates a second-pass review on the answer's own reported confidence, evolving its pipeline against gold scores. None estimates final-answer reliability label-free and repairs it accordingly.

\paragraph{Self-improving memory.}
A recent branch makes memory adapt after deployment. One line assumes correctness signals. Evo-Memory \citep{wei2025evomemory} consumes task-completion feedback, while MemSkill \citep{zhang2026memskill} and Memory-R1 \citep{yan2025memoryr1} learn memory skills with RL against gold training rewards. A label-free line stays on the construction side, Dynamic Cheatsheet \citep{suzgun2026cheatsheet} curating strategy memory at inference and Nemori \citep{ma2025nemori} distilling prediction errors into storage, both writing memory before future queries are known \citep{bhargava2026memaudit}. Closest to us, RMM \citep{tan2025rmm} adapts memory \emph{access} without labels through one RL-tuned reranker rewarded by its answer's citations, without reliability estimates, arbitration, or a notion of safe adaptation. We generalize this utilization-side direction to decorrelated views, reproducible risk stratification, risk-gated repair, and a distilled persistent access policy.

\paragraph{Test-time verification and selective prediction.}
Our estimator descends from another lineage. Sample consistency signals confidence \citep{wang2022selfconsistency} and detects hallucination \citep{manakul2023selfcheckgpt}, though self-consistent errors bound what resampling alone can see \citep{tan2025tooconsistent}. Introspective uncertainty \citep{kadavath2022know} and semantic entropy \citep{kuhn2023semantic,farquhar2024detecting} face the same confident-error blind spot measured in memory QA. Selective prediction turns these estimates into abstain-or-answer policies and consequence-aware agent gates \citep{geifman2019selectivenet,wang2026coin,zhang2026casel}. Recent \emph{disagreement-routed} test-time compute in mathematical reasoning includes sample-disagreement routing \citep{lin2026disagreement}, evidence-gated overrides of a wrong majority \citep{cai2026arbiter}, and gated debate \citep{fan2026imad}, whose ungated variant flips up to 14\% of correct answers. Corrective retrieval re-retrieves on low-quality evidence via supervised reflection tokens, a learned evaluator, or single-view post-generation verifiers \citep{asai2024selfrag,yan2024crag,he2024chainofverification}, while multimodal chain-of-thought frameworks pair adaptive thought invocation and active evidence probing with stepwise sufficiency verification \citep{li2026adroit,li2026aimcot,li2026savecot}. None checks the final answer against an independent reading, none diversifies by \emph{representation}, and their gates are supervised \citep{fan2026imad} or stateless. \dgma{} transplants this lineage to conversational memory reading: views heterogeneously read one store, arbitration uses cited evidence, interventions carry verifiable preconditions, and accepted behavior becomes a reusable policy. To our knowledge, \dgma{} is the first long-term conversational-memory system to derive reproducible label-free error strata from cross-view agreement over one frozen store and to gate selective repair on them at answer time.


\section{Method}
\label{sec:method}

\begin{figure*}[t]
\centering
\includegraphics[width=\textwidth]{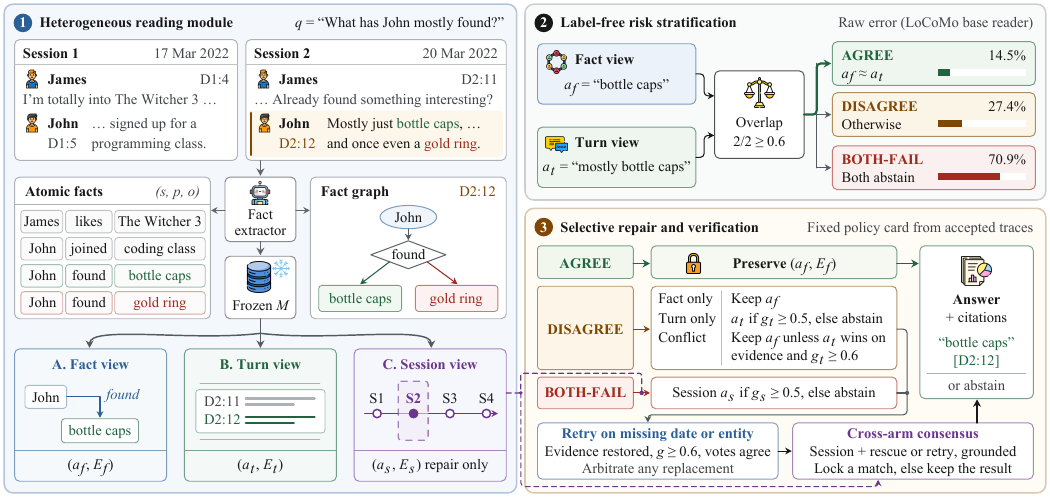}
\caption{\dgma{} overview. Three readings of a frozen store create label-free risk tiers from cross-view agreement. Verified repair preserves agreement and targets disagreement or joint failure; accepted behavior is distilled into a policy card.}
\label{fig:overview}
\end{figure*}

We model a memory system as a pair $(M,\pi)$. The store $M$ is everything the system retains, the raw conversation log together with the structures built once from it, and the access policy $\pi$ maps a question $q$ to an answer using $M$. All adaptation in \dgma{} happens in $\pi$; the store $M$ is never modified (Figure~\ref{fig:overview}).

\subsection{Access as Verification-Gated Adaptation}

A deployed memory system receives no labels, and no signal from the generation pass separates its errors from successes (Section~\ref{sec:analysis}). What remains is to test each answer against a \emph{check}, a label-free predicate $w(q,a,E)\in\{0,1\}$ computed from the system's own traces. Every check below has that form, so no per-query labels or judge feedback enter deployment or repair. Labels are consulted twice at configuration time and never after: the signal audit, validated out of distribution by the LongMemEval transfer, and trigger selection, priced at 0.2 points in Section~\ref{sec:experiments}; $\Lambda$ values come from that audit, never from answer time. A check carries information exactly when its outcome distributes differently over wrong and right answers, measured by the likelihood ratio $\Lambda(w)=P(w\mid\mathrm{err})/P(w\mid\neg\mathrm{err})$.
\begin{equation}
\frac{P(\mathrm{err}\mid w)}{P(\neg\mathrm{err}\mid w)}
= \Lambda(w)\,\frac{P(\mathrm{err})}{P(\neg\mathrm{err})}.
\label{eq:lambda}
\end{equation}
We call a check \emph{admissible} when its $\Lambda$, measured where the check acts, leaves the band $[0.5,2]$; the bound was fixed in advance, every acted-on trigger clears it while every introspective one, binarized at its median, fails it, and the verifiers are audited within the subpopulations where they act. Admissibility is contextual---a predicate uninformative over all answers can still be informative within the subpopulation an action selects (used once, Section~\ref{sec:precond})---and is demanded of \emph{verifiers} too: a trigger merely selects a population, while the check inside carries the licensing information. Self-derived signals fail here: self-agreement compares a reading against itself, and with wrong answers reproduced almost as stably as right ones---86\% against 92\% (Eq.~\ref{eq:bayes})---$\Lambda$ is pinned near $1$; every audited introspective signal sits too close to $1$ to act on, so usable checks must be \emph{manufactured} from readings that fail differently (Section~\ref{sec:multiview}). Checks test necessary access conditions, never answer truth, and follow a single schema.
\begin{equation}
\text{act}\iff w_{\mathrm{trig}}\text{ flags},\qquad
\text{keep}\iff w_{\mathrm{ver}}\text{ holds}.
\label{eq:schema}
\end{equation}
A second requirement is that \emph{a verifier's scope must cover the action's effect scope}. Actions in $\pi$ are answer-local, so a check on the question under repair covers them. An edit to $M$ is not: one write perturbs retrieval for every future question beyond what any answer-local check can bound, so label-free content editing proceeds unverified, and Section~\ref{sec:analysis} measures the consequence as the dilution wall. These two requirements leave the store frozen.

\subsection{Multi-View Reading and Error Stratification}
\label{sec:multiview}

A \emph{view} $v_k=(R_k,G)$ pairs a retrieval scheme $R_k$ over $M$ with a shared answering model $G$ and returns an answer with cited evidence, $(a_k,E_k)=v_k(q,M)$. Answering is tool-constrained: $G$ must cite evidence identifiers from its view or abstain as $a_k=\varnothing$, which makes every check below computable. Three views err differently by construction. The \emph{fact view} $\vf$ retrieves structured atomic facts by hybrid lexical--dense fusion and errs when extraction loses a detail. The \emph{turn view} $\vt$ retrieves raw dialogue windows by embedding similarity and errs when surface text misleads. The \emph{session view} $\vs$ reads whole retrieved sessions and errs when long contexts dilute attention. The fact--turn pair is the most decorrelated and carries the stratifier. The session view shares the turn view's surface reading, so it stays out of the stratifier and supports repair as an extra voter and evidence source.

\begin{figure*}[t]
\centering
\includegraphics[width=\textwidth]{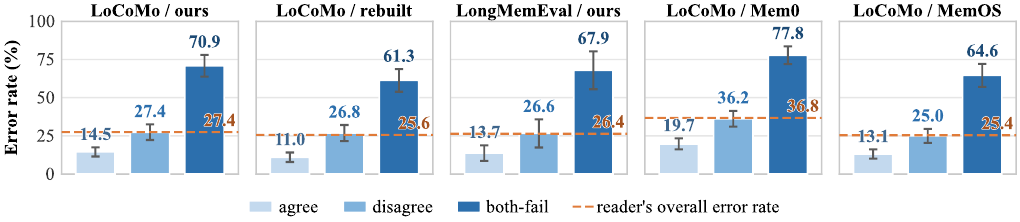}
\caption{Cross-view risk stratification across builds, benchmarks, and readers. Points show per-tier error with cluster-bootstrap 95\% intervals; dashed lines show each reader's overall error.}
\label{fig:strat5}
\end{figure*}

Let $T(a)$ be the content tokens of $a$ after normalization. Answers match, $a\simeq a'$, when $\mathrm{ov}(a,a')=|T(a)\cap T(a')|/\min(|T(a)|,|T(a')|)\ge 0.6$, with dates and lists compared structurally. An abstention matches nothing, so $\varnothing\not\simeq a$, and a format-gate failure is replaced by the abstention before matching. Writing $\perp_k$ for ``$v_k$ abstains or fails its format gate,'' the stratifier is the joint state of agreement and joint failure.
\begin{equation}
S(q)=
\begin{cases}
\agree & a_f\simeq a_t\\[2pt]
\bothfail & \perp_f\wedge\perp_t\\[2pt]
\disagree & \text{otherwise.}
\end{cases}
\label{eq:strat}
\end{equation}
Stratification and the signal audit are measured on a pre-stabilization audit run with base error 29\%, while the Table~\ref{tab:locomo} base reader errs 27.4\%. On this run the outer tiers of $\hat r(s)=\hat P(\mathrm{error}\mid S(q)=s)$ separate sharply from the base rate, at 15\% and 74\% against 29\%. The \disagree{} tier sits at the base itself, carrying no marginal information on this build, and becomes the no-signal default routed to arbitration. Figure~\ref{fig:strat5} shows the ordering reproducing across a from-scratch store rebuild, LongMemEval, and two external readers, with per-tier intervals. The rates are build properties, remeasured wherever the readings change: 14.5\%, 27.4\%, 70.9\% on the base reader of Table~\ref{tab:locomo}; 13.4, 27.3, 64.2 on the stabilized reader hosting the layer. Tier rates score raw pre-format-gate answers; the policy treats a failed format as abstention.

Why is agreement admissible when introspection is not? By Bayes' rule,
\begin{equation}
P(\mathrm{err}\mid\agree)=\frac{P(a_f\simeq a_t\mid\mathrm{err})}{P(a_f\simeq a_t)}\,P(\mathrm{err}).
\label{eq:bayes}
\end{equation}
Agreement conditioned on error requires both views to produce the \emph{same wrong answer}. The value $P(a_f\simeq a_t\mid\mathrm{err})\approx\sum_{a\ne a^*}P_f(a)\,P_t(a)$ is small exactly when the two error distributions place their mass on different wrong answers, with $P_f,P_t$ the views' answer distributions given the question and an error and $a^*$ the correct answer. For two copies of one view, $P_f=P_t$ and this likelihood becomes the view's self-agreement on wrong answers, measured at 86\% against 92\% on right ones, so agreement certifies little; decorrelation is what holds $\Lambda$ away from $1$. The factorization assumes near-independent errors and reads the fuzzy match $\simeq$ as answer identity. Both approximations are absorbed by the measured tiers: Section~\ref{sec:analysis} quantifies the violation, and the 14.5\% residual error inside the agree tier is the shared-failure mass.

\subsection{Risk-Tiered Selective Repair}
\label{sec:repair}

Each tier instantiates Eq.~\ref{eq:schema}. Tier membership is the trigger, actions grow more aggressive as $\hat r$ rises, and outputs are kept only when a verification predicate holds, so every action errs toward inaction. The accept-all counterfactual ablated in Section~\ref{sec:experiments} removes this verifier. The middle tiers verify by grounding, the fraction of an answer's content words covered by its cited evidence, $g(a,E)=|W(a)\cap W(E)|/|W(a)|$ \citep{es2023ragas,min2023factscore}, written $g_t$ for the turn answer. This yields the policy.
\begin{equation}
\pi(q)=
\begin{cases}
a_f & S=\agree\\[2pt]
a_t & \perp_f\wedge\neg\perp_t\wedge g_t\ge 0.5\\[2pt]
\varnothing & \perp_f\wedge\neg\perp_t\\[2pt]
a_f & \neg\perp_f\wedge\perp_t\\[2pt]
\mathrm{Arb}(a_f,a_t) & S=\disagree\\[2pt]
a_s & S=\bothfail\wedge g_s\ge 0.5\\[2pt]
\varnothing & S=\bothfail\ \text{otherwise.}
\end{cases}
\label{eq:policy}
\end{equation}
Equation~\ref{eq:policy} gives each tier's standing output, with cases applied in order; its seven cases refine Eq.~\ref{eq:strat}'s three tiers: the single-abstention cases subdivide disagreement, a failed rescue keeping the abstention, and the grounded session candidate ($g_s$) seeds joint failure. Two overlays follow: targeted retries wherever $\varphi$ fails, then cross-arm consensus. A rescue candidate that fails its check leaves the abstention in place. \textbf{Preserve} is the null instantiation: agreement marks risk at its minimum, so agreements are locked against every downstream mechanism, preventing the regressions unconditioned arbitration is known to cause \citep{fan2026imad}. \textbf{Rescue} triggers on abstention, the designed outcome of citation-constrained reading, and verifies by grounding. An abstention scores zero with certainty, so substituting a grounded candidate has non-negative expected gain where every question has an answer, the case on both evaluated benchmarks; unanswerable inputs would need an abstention-preserving gate we do not build (Section~\ref{sec:analysis}). \textbf{Arbitrate.} The fact view's answer is the incumbent, the turn view's the challenger. $\mathrm{Arb}$ sees only the two answers and their cited evidence---no full context, confidence, or style---selects the better-supported answer, and the challenger must reach $g\ge 0.6$ to replace the incumbent. \textbf{Escalate.} A retry fires wherever the precondition in Eq.~\ref{eq:precond} is violated, most often in the both-fail tier, and the standing output is kept whenever the retry is rejected. \textbf{Consensus across arms.} If arms outside the fact--turn pair, the session view and a rescue or retry candidate, produce matching grounded answers for a non-agree question, that answer is locked ahead of any single arm's output. This step consumes candidates the per-arm gates rejected (Section~\ref{sec:experiments}) while leaving the arbiter's inputs untouched, and it is itself an admissible verifier: matching grounded answers from decorrelated arms re-instantiate the agreement check, so a rejected candidate re-enters only under this stricter cross-arm test.

\subsection{Verifiable Preconditions and the Policy Card}
\label{sec:precond}

Escalation must decide without labels whether a retrieval intervention worked, an unobservable outcome, so each intervention $I$ has a causally upstream precondition $\varphi_I(q,E)\in\{0,1\}$ that a string-level test can check. The \emph{date} precondition requires a when-question to cite dated evidence. The \emph{entity} precondition requires a proper name in $q$ to appear in the retrieved text. The \emph{coverage} precondition requires the pool to cover question content words. The same predicate serves twice.
\begin{equation}
\begin{aligned}
&\text{fire } I \iff \varphi_I(q,E)=0 \wedge S(q)\ne\agree,\\
&\text{accept } a' \Rightarrow \varphi_I(q,E')=1 \wedge g(a',E')\ge 0.6.
\end{aligned}
\label{eq:precond}
\end{equation}
Its violation triggers query fan-out toward the missing item with reciprocal-rank fusion, and its satisfaction afterwards enforces a necessary condition: a retry that never brings the missing item into the pool cannot be right and is discarded. This is Eq.~\ref{eq:schema} at its tightest: $\varphi$ is both the trigger and the core of the verifier, with the grounding conjunct as guard. Acceptance further requires agreement among retry samples and, when a standing answer would be replaced, evidence-constrained arbitration (Section~\ref{sec:repair}). The retry vote is the one use of contextual admissibility: resampling agreement is uninformative over all answers (Section~\ref{sec:analysis}), but the gate applies it only inside the error-rich subpopulation $\varphi$ selects, as a guard against unstable rewrites. The coverage precondition survives as a diagnostic; its retry trigger is disabled in the final configuration (Section~\ref{sec:experiments}).

Because every check is a discrete test, accepted behavior compresses into a human-readable \emph{policy card} serializing Eq.~\ref{eq:schema} as about a dozen trigger--action--verification rules plus the tier map of Eq.~\ref{eq:strat}. The card always reads the fact--turn pair its tier map consumes and invokes the session view and retries only where triggers fire; it is fit once on accumulated LoCoMo traces, frozen, evaluated unchanged on LoCoMo and held-out on LongMemEval.

\begin{table*}[t]
\centering
\footnotesize
\setlength{\tabcolsep}{5pt}
\begin{tabular}{lrrrrrr}
\toprule
System & \multicolumn{1}{c}{Multi-hop} & \multicolumn{1}{c}{Temporal} & \multicolumn{1}{c}{Open-dom.} & \multicolumn{1}{c}{Single-hop} & \multicolumn{1}{c}{Overall $J$} & \multicolumn{1}{c}{Rec. (\%)}\\
\midrule
\multicolumn{7}{l}{\emph{Published systems, re-run under our frozen protocol (same judge, snapshot, and question list)}}\\
LangMem     & 56.7 & 24.0 & 50.0 & 68.3 & 55.8 & \textemdash\\
MemoryOS    & 59.2 & 39.3 & 42.7 & 65.6 & 57.5 & \textemdash\\
A-Mem       & 28.0 & 73.8 & 80.2 & 58.7 & 57.6 & \textemdash\\
Zep         & 52.1 & 54.2 & 33.3 & 65.9 & 58.9 & \textemdash\\
RAG         & 38.3 & 50.2 & 67.7 & 72.3 & 61.2 & \textemdash\\
Mem0        & 51.8 & 56.7 & 74.0 & 68.3 & 63.2 & \textemdash\\
MIRIX       & 54.3 & 68.5 & 46.9 & 68.3 & 64.4 & \textemdash\\
LightMem    & 57.8 & 66.4 & 52.1 & 78.2 & 70.4 & \textemdash\\
Memobase    & 64.5 & 81.3 & 53.1 & 73.1 & 72.0 & \textemdash\\
Full-context& 57.8 & 59.8 & 77.1 & 82.0 & 72.7 & \textemdash\\
EMem        & 63.1 & 72.3 & 54.2 & 79.4 & 73.4 & \textemdash\\
MemOS       & 66.7 & 73.8 & 55.2 & 79.8 & 74.6 & \textemdash\\
\midrule
\multicolumn{7}{l}{\emph{The same repair layer installed on those readers (identical constants)}}\\
A-Mem + \dgma{}       & 30.1 & 78.5 & 81.3 & 68.3 & 64.2 & 15.6\\
RAG + \dgma{}         & 39.7 & 57.0 & 70.8 & 79.1 & 66.8 & 14.4\\
Mem0 + \dgma{}        & 54.3 & 65.7 & 78.1 & 77.3 & 70.7 & 20.4\\
Full-context + \dgma{}& 58.9 & 65.4 & 80.2 & 87.8 & 77.3 & 16.8\\
EMem + \dgma{}        & 66.0 & 77.9 & 59.4 & 85.5 & 78.7 & 19.9\\
MemOS + \dgma{}       & 68.4 & 79.4 & 58.3 & 85.5 & 79.4 & 18.9\\
\midrule
\multicolumn{7}{l}{\emph{Our reader}}\\
Memory base                    & 67.7 & 63.6 & 47.9 & 80.5 & 72.6 & \textemdash\\
\quad + answer-format stabilization & 67.0 & 64.2 & 52.1 & 83.4 & 74.4 & \textemdash\\
\best{\dgma{} (full)}          & \best{70.2} & \best{73.5} & \best{52.1} & \best{89.9} & \best{80.5} & \best{23.8}\\
\quad \dgma{}, 2-fold held-out config.  & 69.9 & 73.2 & 52.1 & 89.8 & 80.3 & 23.0\\
Policy card (distilled)        & 69.1 & 70.4 & 51.0 & 87.3 & 78.2 & 14.8\\
\midrule
\multicolumn{7}{l}{\emph{Answer-time compute baselines (existing technique, sample-and-vote)}}\\
base + self-consistency@5 & 68.8 & 64.8 & 50.0 & 81.8 & 73.9 & 4.7\\
Mem0 + self-consistency@5 & 53.2 & 57.3 & 75.0 & 69.6 & 64.4 & 3.3\\
\bottomrule
\end{tabular}
\caption{LoCoMo LLM-as-a-Judge scores by question type ($n{=}1540$; categories 1--4, adversarial excluded). All rows use the same pinned \texttt{gpt-4o-mini} answering model, binary judge, and question list. Layered rows retain each system's reader as one view. $\mathrm{Rec.}=100\,\Delta J/(100-J_{\mathrm{reader}})$; for \emph{Our reader}, it is relative to the stabilized base (74.4). Bold marks the full configuration.}
\label{tab:locomo}
\end{table*}


\section{Experiments}
\label{sec:experiments}

\subsection{Setup}

We evaluate the pruned DGMA configuration on both benchmarks. LoCoMo \citep{maharana2024locomo} has 10 conversations and 1{,}540 questions over four categories after excluding the adversarial category following \citealp{chhikara2025mem0}. LongMemEval-S \citep{wu2024longmemeval} has 500 questions; views, gates, thresholds, and policy card are identical on both, with LoCoMo as the development benchmark. All answering and adaptation use a pinned \texttt{gpt-4o-mini} snapshot. The LoCoMo judge is the Mem0 harness's binary protocol on the same model (robustness checks in Section~\ref{sec:cost}), and LongMemEval is scored by its official GPT-4o judge. Per-category numbers group by gold \emph{id}, LoCoMo's id-to-name mapping being undocumented, columns following the majority naming; temporal claims survive via the date precondition's firing log. Answer-time cost is prompt plus completion tokens per question, metered method-side \citep{chhikara2025mem0,rasmussen2025zep}. Paired comparisons use McNemar's test, and intervals use conversation-level cluster bootstrap (10 clusters).

LoCoMo doubles as development and reporting benchmark, so we draw the label boundary explicitly. Judged scores never reach the answering path; their two configuration-time uses are the signal audit and trigger selection (Section~\ref{sec:method}), and the latter is not load-bearing: across all 126 conversation-level 5/5 splits, re-selection on the development half retains a held-out mean of $+5.9$ (minimum $+4.3$) against $+5.9$ with none. Gate constants are round numbers fixed before evaluation and never swept; independent full-context reproductions span 71.6--72.9 under this protocol, our row at 72.7 inside the band and the base reader adjacent at 72.6.

\subsection{Main Results}

Table~\ref{tab:locomo} carries the paper's quantitative claims; every row runs under one frozen protocol. The re-run block reproduces the construction lineage across twelve systems, most falling below the full-context reference that our base reader, EMem, and MemOS reach or exceed. \dgma{} adds $+7.7$ without modifying storage: $+1.8$ from answer-format stabilization (a reader-side prompt fix) and $+5.9$ from the layer with every trigger enabled, reaching 80.3 through rescue $+33/{-}0$, arbitration $+61/{-}20$, escalation $+15/{-}6$, and consensus $+8/{-}0$, yielding a net gain of $+91$ correct answers. Two-fold held-out reconfiguration confirms 80.3, no question answered by a pipeline configured on its own conversation. One label-informed pruning, disabling the coverage retry, adds the remaining 0.2 to 80.5; against the base reader that point flips 160 answers wrong-to-right against 38 (exact McNemar $p<2\times10^{-17}$, descriptive under clustering; cluster 95\% CI $[5.8, 9.9]$). Abstention filling supplies $+2.1$ of the $+5.9$, correction the other $+3.8$. The mechanism needs no abstention supply: the six layered readers rarely abstain yet rescue supplies only 31 of their 532 net flips; forcing the stabilized reader to answer converts its 85 abstentions into 9 correct guesses against rescue's 33 with none harmed. Gains concentrate where errors are retrieval-locatable: single-hop reaches 89.9 and temporal rises $+9.3$, the date precondition directing escalation's retries and arbitration supplying most flips. The edge is open-domain, the highest-error category, which does not move: decorrelated re-reading repairs answers some view can locate, not the open-ended synthesis no agreement between readings can see.

\dgma{} exceeds every self-reported figure under this answering model and judge family, MemOS's 75.80 \citep{li2025memos} and Memobase's 75.78 \citep{memobase2025locomo} included. Higher numbers under other protocols do not transfer: MIRIX's 85.4 on a GPT-4.1-family stack re-runs at 64.3--64.4 under \citealp{li2025memos} and ours.

The layer is defined over $(M,\pi)$, not over our store, so it installs at identical constants on each re-run system. The \emph{fraction of base errors recovered} tracks view decorrelation: largest for Mem0, whose derived-fact reader fails unlike a raw-text view, and smallest for RAG and A-Mem, whose readers share the turn view's surface bias. Even the full-context host gains $+4.7$, its views reading truncated subsets of the same text, so truncation itself decorrelates ($r_{ft}=0.34$). Error recovery correlates with the fact--turn error correlation $r_{ft}$ measured on each host's own traces, with Spearman $\rho=-0.86$ over all seven readers and $-0.77$ over the six external hosts. Our reader is the designed extreme: its base \emph{is} the fact view, the most decorrelated from the raw-text repair views; its 23.8\% recovery, the largest in the table, is the mechanism's own prediction. Self-consistency@5 recovers only $+1.3$ on our reader and $+1.2$ on Mem0's because confident errors are self-consistent; at equal or larger budgets, risk-directed repair recovers five to six times the fraction of reader errors; nearest answer-time neighbors close little more, gap-directed single-view retries (EviMem-style) reaching 75.9 and a citation-tuned reranker (RMM-style) 75.2 at like budgets, 5.8\% and 3.0\% of reader errors against the layer's 23.8\%.

\subsection{LongMemEval, One Configuration, Run Once}

Table~\ref{tab:lme} evaluates the pruned LoCoMo configuration on LongMemEval-S, run once without benchmark-specific adaptation, the base frozen before the run; the $+5.8$ carries a question-level bootstrap interval of $[2.1, 9.4]$. Across both benchmarks, the layer's paired per-category gains show the mechanism's signature rather than uniform lift. The largest gains are temporal---$+9.3$ on LoCoMo and $+12.8$ on LongMemEval---where the date precondition selects the questions and arbitration supplies most of the flips. Single-session-user is near ceiling; among the remaining types, multi-session gains least, consistent with residual errors being ingestion coverage gaps that agreement cannot see. Under our stack, Mem0 re-runs at 61.4 and MemOS at 70.2, inside published reproduction spans of 53.6--66.4 \citep{fang2026lightmem,li2026timem,li2025memos} and 68.7--77.8 \citep{li2026timem,li2025memos}.

\begin{table}[t]
\centering
\footnotesize
\setlength{\tabcolsep}{2pt}
\begin{tabular}{lrrrrrrr}
\toprule
System & SSU & SSA & SSP & MS & TR & KU & Ov.\\
\midrule
\multicolumn{8}{l}{\emph{Reported anchors, protocols differ}}\\
Full-context$^c$ & 78.6 & 89.3 & 6.7  & 38.3 & 42.1 & 78.2 & 55.0\\
Mem0$^d$         & 82.9 & 26.8 & 90.0 & 63.2 & 72.2 & 66.7 & 66.4\\
Memobase$^d$     & 92.9 & 23.2 & 80.1 & 66.9 & 75.9 & 89.7 & 72.4\\
MemOS$^d$        & 95.7 & 67.9 & 96.7 & 70.7 & 77.4 & 74.3 & 77.8\\
EMem-G$^e$       & 87.0 & 87.5 & 32.2 & 73.6 & 74.8 & 94.4 & 77.9\\
\midrule
\multicolumn{8}{l}{\emph{Ours, one frozen protocol}}\\
Base (ours, frozen) & 91.4 & 80.4 & 73.3 & 63.9 & 71.4 & 73.1 & 73.6\\
\best{\dgma{} (frozen)}    & \best{92.9} & \best{85.7} & \best{83.3} & \best{66.2} & \best{84.2} & \best{75.6} & \best{79.4}\\
Policy card (frozen)       & 91.4 & 83.9 & 76.7 & 66.9 & 82.7 & 74.4 & 78.2\\
\bottomrule
\end{tabular}
\caption{LongMemEval-S accuracy (500 questions; SSU/\allowbreak{}SSA/\allowbreak{}SSP/\allowbreak{}MS/\allowbreak{}TR/\allowbreak{}KU denote single-session user/\allowbreak{}assistant/\allowbreak{}preference, multi-session, temporal, and knowledge update; $n=70/56/30/133/133/78$). Our rows reuse the frozen LoCoMo configuration and official judge. Other rows follow their cited protocols ($^c$\citealp{tang2026mnemis}, $^d$\citealp{li2025memos}, $^e$\citealp{zhou2025emem}; 470 non-abstention questions for $^e$), so overalls need not equal weighted cells.}
\label{tab:lme}
\end{table}

\subsection{Ablations}

Table~\ref{tab:ablation} removes one mechanism at a time; the grid separates the layer's two jobs. Repair is representational: removing the turn view costs 4.9, and the same-view variant with gates and arbitration intact reaches 75.3, isolating 5.2 points as decorrelation rather than ensembling. Protection is the stratifier's: removing it exposes the locked agree majority to arbitration for $-2.5$. Removing gates forfeits 2.8, unverified swaps breaking answers the gates kept; the retry-sample vote's $-0.4$ fits its guard role (Section~\ref{sec:precond}); the contrast row prices content editing. Leave-one-arm-out runs score $-2.4$ without arbitration, $-1.1$ without escalation, and $-0.5$ without consensus, half-widths $\pm 0.6$--$\pm 0.9$, the smallest crossing zero.

\begin{table}[t]
\centering
\footnotesize
\setlength{\tabcolsep}{1.5pt}
\begin{tabular}{lrr}
\toprule
Ablation & $\Delta$ Overall $J$ & 95\% CI\\
\midrule
\multicolumn{3}{l}{\emph{Representation diversity (\S\ref{sec:method})}}\\
w/o turn view & $-4.9$ & $[-6.4,-3.4]$\\
w/o session view & $-0.9$ & $[-1.8,\ 0.0]$\\
same-view resampling $\times$3 & $-5.2$ & $[-6.8,-3.7]$\\
\midrule
\multicolumn{3}{l}{\emph{Stratification and gates (\S\ref{sec:method})}}\\
w/o stratification (arbitrate all) & $-2.5$ & $[-3.7,-1.3]$\\
w/o gates (accept arb.\ winners) & $-2.8$ & $[-4.1,-1.6]$\\
w/o abstention rescue & $-2.1$ & $[-3.0,-1.2]$\\
\midrule
\multicolumn{3}{l}{\emph{Predicates (\S\ref{sec:method})}}\\
w/o $\varphi$ pre-gate (accept all retries) & $-0.7$ & $[-1.5,\ 0.1]$\\
w/o retry-sample vote & $-0.4$ & $[-1.1,\ 0.3]$\\
\midrule
\multicolumn{3}{l}{\emph{Contrast with content editing$^*$}}\\
re-extraction / fact addition / rewriting & \multicolumn{2}{r}{$-3.8$ / $-3.5$ / $-3.9$}\\
\bottomrule
\end{tabular}
\caption{LoCoMo ablations with conversation-cluster bootstrap 95\% CIs. Deltas use full \dgma{} as reference, except content editing, which uses the 72.6 base reader; intervals crossing zero are directional.}
\label{tab:ablation}
\end{table}

\subsection{Cost and Judge Robustness}
\label{sec:cost}

\begin{figure}[t]
\centering
\includegraphics[width=\columnwidth]{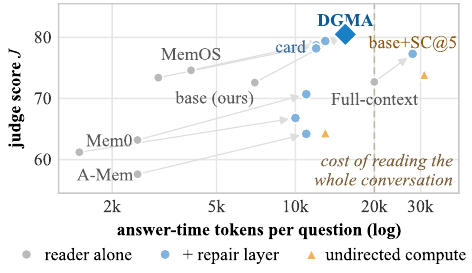}
\caption{LoCoMo score versus answer-time tokens per question (log scale). Arrows add the same layer; our DGMA point uses the pruned configuration and includes $+1.8$ reader stabilization.}
\label{fig:pareto}
\end{figure}

Figure~\ref{fig:pareto} prices the operating points: undirected resampling spends where answers were already right, risk-directed allocation where errors live, echoing collision-aware heuristic search \citep{chu2026collision}. The pruned configuration scores 80.5 at 15.5k tokens per question, versus 72.7 at an estimated 20k for our full-context baseline; the unpruned configuration scores 80.3 at 22.6k. The policy card keeps most of the gain at 12k, while self-consistency@5 uses 31k for $+1.3$.

\paragraph{Judge robustness.}
Re-scoring the frozen answers under five evaluators, one outside the answering model's family, keeps the gain between $+6.5$ and $+7.9$; additional checks include a blinded 120-question human audit matching on 110 and a 0.2-point same-judge repeatability bound.


\section{Analysis}
\label{sec:analysis}

\paragraph{Introspective signals fail, structural signals work.}
The signal audit shows internal signals near $\Lambda=1$ despite 72.5\% confidently reproduced errors, while structural signals separate. At 54\% coverage, tier risk yields 14.5\% error versus 25.9\% for self-consistency and 28.3\% for verbalized confidence. Letting the correlated turn and session views outvote the fact view is net-negative at $+11/{-}15$; fact--turn error correlation is 0.21, versus 0.83 for a same-view resample, and agreement has $\Lambda=0.43$, echoing view-specific filtering that preserves high-frequency anomalies across heterogeneous graphs \citep{li2025chisquare}.

\paragraph{The dilution wall, why not edit memory content.}
All three label-free editors fail at full scale: re-extraction $-3.8$, targeted fact addition $-3.5$, and faithful rewriting $-3.9$. They gain $+0.1$--$+0.5$ at 25\% of conversations but turn negative by 50\% as added material displaces answering facts from the top-$k$ pool. Thus even \emph{correct, relevant} memory can hurt under a fixed budget \citep{liu2024lostmiddle,cuconasu2024noise}, much as unselective pooling in personalized user-history modeling motivates decoupled precision--diversity views and preference-reweighted LLM representations \citep{li2024category,li2026cpgrecplus}; answer-local checks miss the global displacement while each edit appears profitable.

\paragraph{Limitations, where the framework cannot see.}
The agree tier still errs 14.5\% when both readings fail in the same direction; rescue assumes answerable questions and lacks an abstention-preserving gate for unanswerable inputs; and arbitration keeps a fixed challenger position (symmetric variant $-1.0$; positional bias, \citealp{zheng2023judging}, unexcluded). Robustness spans seven readers and five judge protocols, three in the answering model's family, but not alternative answering models; a self-separating backbone may reduce the need for decorrelation.


\section{Conclusion}

Conversational memory fails silently under one reading path. Checking answers against decorrelated readings gave $+5.9$ and $+5.8$ layer gains on LoCoMo and LongMemEval; label-free adaptation succeeded in reading, not in rewriting.


{\small
\bibliography{refs}
}

\clearpage
\setcounter{table}{0}
\setcounter{figure}{0}
\setcounter{equation}{0}
\renewcommand{\thetable}{S\arabic{table}}
\renewcommand{\thefigure}{S\arabic{figure}}
\renewcommand{\theequation}{S\arabic{equation}}
\renewcommand{\arraystretch}{1.05}
\appendix
\section{Label-Free Signal Audit}
\label{app:signals}

Table~\ref{tab:signals} audits candidate label-free signals against external judgments; audit outputs never feed back into the system. Internal signals---verbalized confidence, resampling agreement, retrieval-score margins, and answer length---sit at $\Lambda\approx 1$ because 72.5\% of errors are confidently and consistently produced, while structural signals depart from the base rate. The likelihood ratio derives from precision $p$ and base rate $b$ as $\Lambda=[p/(1-p)]/[b/(1-b)]$. The dated-evidence and entity checks fire when cited evidence lacks, respectively, a date pattern or a question entity under exact or alias match; low-rank citation fires below retrieval rank 5.

\section{Stratification Reproducibility}
\label{app:strat}

\begin{figure}[ht]
\centering
\includegraphics[width=\columnwidth]{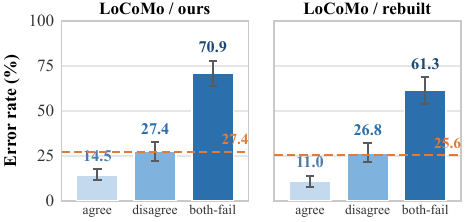}
\caption{Agreement-based error stratification is stable and reproducible. Measured tier error rates on the original and fully rebuilt stores appear against each build's base rate.}
\label{fig:strat}
\end{figure}

Figure~\ref{fig:strat} shows that the tiers of Equation~3 separate from the base rate and reproduce after a full store rebuild. Unlike the 5.8/34.8/66.7 pattern from \emph{sample} disagreement in mathematical reasoning \citep{lin2026disagreement}, memory resampling is flat (Table~\ref{tab:signals}); our stratifier therefore compares representations. In every question category, agree is at least 8.9 points below the base rate and both-fail at least 31.4 above it. Table~\ref{tab:tiers} shows the same order across datasets and readers, with weighted tiers recovering each reader's base error.

\begin{table}[ht]
\centering
\footnotesize
\setlength{\tabcolsep}{1.5pt}
\begin{tabular}{llrrr}
\toprule
Signal & Type & $n$ & $P(\mathrm{err}\mid w)$ & $\Lambda$\\
\midrule
abstention & struct. & 121 & 100\% (rec.\ 27\%) & $\gg 1$\\
both views fail & struct. & 262 & 74\% & 7.0\\
when-q w/o dated evidence & struct. & 188 & 65\% & 4.5\\
named entity absent & struct. & 243 & 58\% & 3.4\\
$\varphi$ unmet after retry & struct. & 157 & 53\% & 2.8\\
cross-view agreement & struct. & 864 & 15\% & 0.43\\
\midrule
self-consistency & introsp. & 770 & 30.1\% & 1.05\\
verbalized confidence & introsp. & 770 & 31.2\% & 1.11\\
retrieval-score margin & introsp. & 770 & 28.4\% & 0.97\\
answer length & introsp. & 770 & 27.8\% & 0.94\\
low-rank citation & retrieval & 309 & 16.5\% & 0.48\\
\bottomrule
\end{tabular}
\caption{Label-free signals audited on LoCoMo, with $n$ the number of questions each signal fires on. Continuous introspective scores are binarized at their sample median, firing on the worse half ($n=770$). The base error rate is 29\% over 1540 questions. Structural signals separate from $\Lambda=1$ in both directions, and signals with $\Lambda<1$ are protective, firing on likely-correct answers. Introspective ones do not separate.}
\label{tab:signals}
\end{table}

\noindent\begin{minipage}{\columnwidth}
\section{Worked Repair Traces}
\label{app:cases}

Figure~\ref{fig:cases} shows one frozen LoCoMo repair trace for each standing arm: rescue, arbitration, and escalation. Each panel gives the question, competing readings and evidence, gate decision, and flip; gold labels appear only as post-hoc outcomes and were never available to the method.
\end{minipage}

\begin{figure*}[t]
\centering
\footnotesize
\setlength{\fboxsep}{5pt}
\fbox{\begin{minipage}[t]{0.30\textwidth}
\textbf{Rescue}\hfill\texttt{conv-47:qa:149}\\[1.5pt]\hrule\vspace{3.5pt}
\textbf{Q:} What is the name of John's cousin's dog?\\[2pt]
\emph{Fact view:} twelve dog-related facts retrieved (\texttt{John\,|\,wants\,|\,a dog}; \texttt{the pup\,|\,is named\,|\,Ned}; \ldots), none names the cousin's dog $\Rightarrow$ abstains.\\[2pt]
\emph{Turn view:} cites \texttt{turn\_D31:21} ``\ldots here is my cousin's dog. \emph{What's their name?} \ldots Their name is Luna.''\\[2pt]
\emph{Gate:} grounding $1.0\ge0.5$, candidate replaces the abstention.\\[2pt]
\emph{Final:} Luna \hfill base 0 $\to$ final 1
\end{minipage}}\hfill
\fbox{\begin{minipage}[t]{0.30\textwidth}
\textbf{Arbitrate}\hfill\texttt{conv-26:qa:121}\\[1.5pt]\hrule\vspace{3.5pt}
\textbf{Q:} Who performed at the concert at Melanie's daughter's birthday?\\[2pt]
\emph{Fact view (incumbent):} extraction kept the dated event but lost the performer $\Rightarrow$ answers with a restatement of the celebration.\\[2pt]
\emph{Turn view (challenger):} cites \texttt{turn\_D11:3} ``\ldots It was Matt Patterson \ldots'', grounding $1.0\ge0.6$.\\[2pt]
\emph{Arbiter (evidence only):} ``B names the performer; A does not specify it.''\\[2pt]
\emph{Final:} Matt Patterson \hfill base 0 $\to$ final 1
\end{minipage}}\hfill
\fbox{\begin{minipage}[t]{0.30\textwidth}
\textbf{Escalate}\hfill\texttt{conv-49:qa:59}\\[1.5pt]\hrule\vspace{3.5pt}
\textbf{Q:} When did Sam and his friend decide to try kayaking?\\[2pt]
\emph{Session-view candidate (both-fail tier):} ``\ldots decided to try kayaking now'' $\Rightarrow$ when-question without dated evidence, $\varphi$ fires.\\[2pt]
\emph{Retry:} a fan-out of four reformulated queries reaches the time-absolute fact extracted from the session of 14 October 2023.\\[2pt]
\emph{Gate:} $\varphi$ restored, vote 3/3, grounding 1.0, wins arbitration.\\[2pt]
\emph{Final:} 14 October 2023 \hfill base 0 $\to$ final 1
\end{minipage}}
\caption{One verbatim repair per standing repair arm, drawn from the frozen LoCoMo run and identified by question id. Gold labels are shown only as the post-hoc judged outcome (right of each panel) and were never visible to any mechanism.}
\label{fig:cases}
\end{figure*}

\section{Judge Robustness}
\label{app:judges}

\begin{figure}[t]
\centering
\includegraphics[width=\columnwidth]{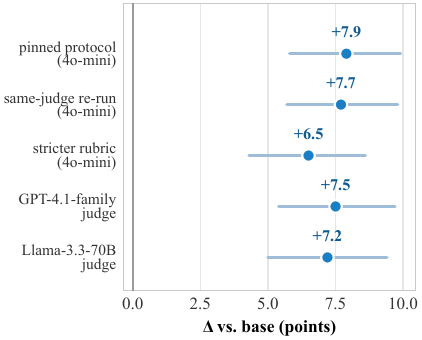}
\caption{\dgma{} minus base on frozen answers under five evaluators, with cluster-bootstrap 95\% intervals. The pinned-protocol interval $[5.8, 9.9]$ is the McNemar-tested headline comparison; no evaluator moves the gain below $+6$.}
\label{fig:judges}
\end{figure}

Figure~\ref{fig:judges} re-scores the same frozen answers under five evaluators, quantifying the robustness claim of Section~4 in the main paper. The pinned-protocol gain of $+7.9$ carries a McNemar-tested cluster-bootstrap interval of $[5.8, 9.9]$; re-scoring under a same-judge re-run, a stricter rubric, and a GPT-4.1-family judge moves the gain to $+7.7$, $+6.5$, and $+7.5$, and an open-weights judge outside the answering model's family entirely (Llama-3.3-70B) scores the frozen base at 71.9 against \dgma{}'s 79.1, a $+7.2$; no evaluator drops the gain below $+6$. A blinded 120-question human audit matches the automated judge on 110, and five same-judge re-scorings bound repeat-run noise at 0.2 points, so the measured repair is not an artifact of any single evaluator's rubric.

\section{Decorrelation Versus Redundancy}
\label{app:decorrelation}

\begin{figure}[t]
\centering
\includegraphics[width=\columnwidth]{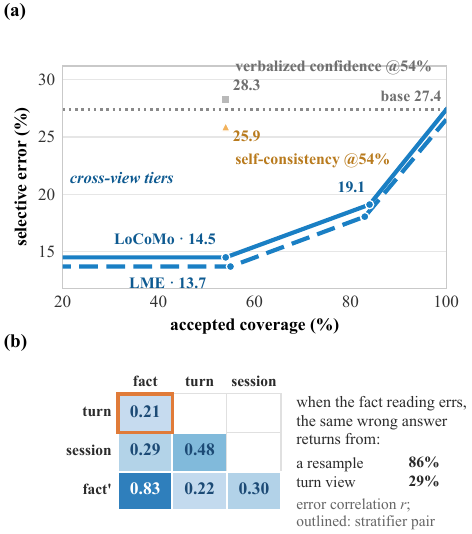}
\caption{Structural signals separate error where introspective signals do not. \textbf{(a)} Selective error against accepted coverage when questions are admitted in signal order. The cross-view tier curves are computed exactly from the tier shares and error rates of Table~\ref{tab:tiers}, on LoCoMo and transferred to LongMemEval; marked points are the agree and agree$+$disagree boundaries. Introspective signals are shown at matched 54\% coverage, where both sit near the 27.4\% base rate (25.9 self-consistency, 28.3 verbalized confidence); per-question orderings are pending. Labels are used only to score retained subsets, never by the signals. \textbf{(b)} Pairwise error correlation $r$ between readings of one frozen store on the LoCoMo audit run, over the fact, turn, and session views and a resample of the fact view (fact$'$). The stratifier rests on the least-correlated fact--turn pair, outlined at $r_{ft}=0.21$.}
\label{fig:signals}
\end{figure}

Two experiments pin down the decorrelation claim of Section~3 of the main paper. Under \emph{repetition}, wrong answers survive single-view resampling at 86\%, near the 92\% self-agreement of right answers, so self-agreement certifies almost nothing. Under \emph{correlated views}, turn and session views share a surface-reading bias, and jointly outvoting the fact view flips $+11/{-}15$, a net loss. Pairwise error correlations make the geometry explicit, as Figure~\ref{fig:signals}(b) charts. The fact--turn pair correlates at 0.21, fact--session at 0.29, turn--session at 0.48, and resamples of one view at 0.83, so the stratifier rests on the least correlated pair while the session view shares the turn view's bias. Both failures vanish with representationally distinct votes. Figure~\ref{fig:signals}(a) restates the audit in the selective-prediction frame: admitting questions in tier-risk order holds selective error far below every introspective ordering at matched coverage. Preconditions are also live signals. Blindly replacing every escalation-triggered answer with its retry is zero-sum because 51.8\% of candidates are correct against 50.9\% of incumbents. Conditioning on $\varphi$ separates them. Satisfied retries are correct 63.5\% against 47.1\% when unmet, and the deployed $\varphi$-led gate yields $+15/{-}6$ against the unmet group's $+10/{-}22$. The other verifiers separate the same way where they act: accepted rescue candidates err 19.5\% against the certain loss of the abstentions they replace, and swapped-in challengers err 26\% against the 50\% of the incumbents they displace (full audit in Table~S7). Oracle tier assignment lifts the machinery by $+4.6$ points to 85.1, the headroom left in the strata. A variant gate dropping $\varphi$ and relying on sampling agreement and arbitration alone admits a nearly identical set at $+14/{-}5$ at several times the token cost, so the mechanical check carries the licensing information.

\begin{figure}[t]
\centering
\includegraphics[width=\columnwidth]{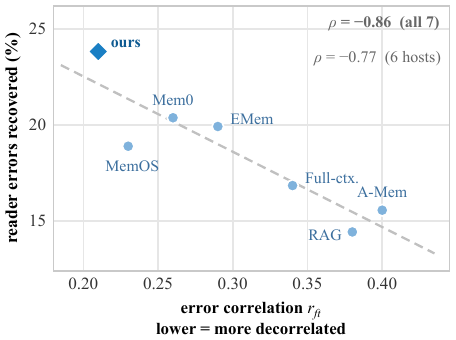}
\caption{Recovery tracks decorrelation. Each point is one reader hosting the layer at identical constants: the fraction of that reader's errors repaired (Rec.\ of Table~1 in the main paper) against the fact--turn error correlation $r_{ft}$ from Table~\ref{tab:tiers}. Our reader (diamond) is the designed extreme, since its base \emph{is} the fact view. The trend line is a least-squares fit over all seven points.}
\label{fig:transfer}
\end{figure}

The same geometry predicts where the layer transfers. Figure~\ref{fig:transfer} plots the fraction of each host reader's errors the layer recovers against the fact--turn error correlation $r_{ft}$ measured on that host's traces (Table~\ref{tab:tiers}). Recovery falls as the readings correlate, Spearman $\rho=-0.86$ over all seven readers and $-0.77$ over the six external hosts, with two local inversions left as measured. The seven hosts share one question set and the same repair views, so the cross-host trend is an association; a within-reader intervention gives it a handle. Swapping 25/50/75\% of the turn view's windows for fact-view paraphrases raises $r_{ft}$ to 0.35/0.52/0.68 and lowers the layer's recovery to 18.8/13.2/8.6\%, reproducing the cross-host slope inside one reader where store, questions, and gates are all held fixed.

\section{Per-Category Gains}
\label{app:catdelta}

\begin{figure}[t]
\centering
\includegraphics[width=\columnwidth]{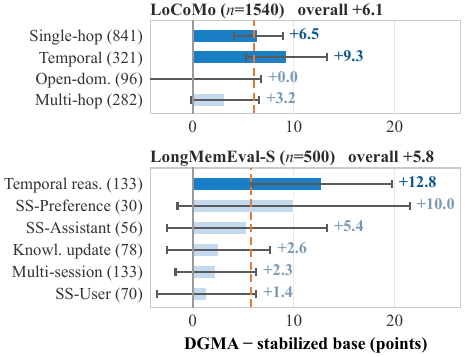}
\caption{Paired per-category gains of the gated layer, \dgma{} minus the stabilized reader on LoCoMo and minus the frozen base on LongMemEval, so both panels isolate the same quantity, with category sample sizes in parentheses and conversation-level (LoCoMo) or question-level (LongMemEval) cluster-bootstrap 95\% intervals, computed from Tables~1 and 2 of the main paper. Gains concentrate where errors are numerous (single-hop) or where the date precondition fires (temporal); lighter bars mark categories whose interval crosses zero.}
\label{fig:catdelta}
\end{figure}

Figure~\ref{fig:catdelta} aligns the paired per-category gains of the layer on both benchmarks with cluster-bootstrap intervals, against the stabilized reader on LoCoMo so that the two profiles isolate the same quantity. The sample-size-weighted means of the category deltas recover the layer's overall $+6.1$ and $+5.8$ to within cell rounding.

\section{Content Editing at Scale}
\label{app:dilution}

\begin{figure}[t]
\centering
\includegraphics[width=\columnwidth]{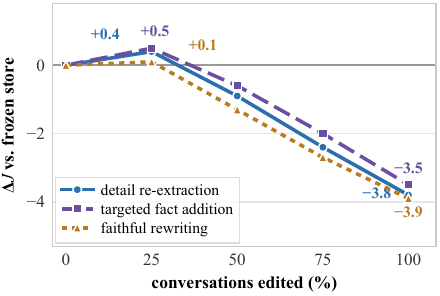}
\caption{Overall $J$ change against the frozen store as label-free content edits scale from none to every conversation, one line per operator. Every operator is mildly positive at 25\% of conversations edited and negative by 50\%.}
\label{fig:dilution}
\end{figure}

Figure~\ref{fig:dilution} traces the three label-free content-editing operators of the main paper as edits scale from none to every conversation; the 25\% and 75\% points average four random conversation subsets of sizes 2--3 and 7--8, while 50\% and 100\% are single runs over 5 and all 10 conversations. Edits are locally neutral to mildly positive at small scale, cross into net loss between 25\% and 50\% of conversations edited, and end at the full-scale losses of $-3.8$, $-3.5$, and $-3.9$ that the main paper reports. The crossing, not the endpoint, is the dilution wall: each local edit still looks profitable while the pool it displaces degrades globally. Three controls separate displacement from mere scale. Edits derived only from a development half of the questions still cost $-3.5$, $-3.2$, and $-3.6$ on the held-out half at full scale, so the loss is not question-conditioned overfitting; the top-$k$ pool's recall of originally-answering facts falls from 87.4\% to 81.9\% under full-scale re-extraction, the displacement measured directly; and doubling the fact depth $k_f$ to 24 restores only $+1.4$ of the 3.8-point loss at higher cost, so the wall is displacement under a budget, not context length alone.

\section{The Unpruned Flip Ledger}
\label{app:ledger}

\begin{figure}[t]
\centering
\includegraphics[width=\columnwidth]{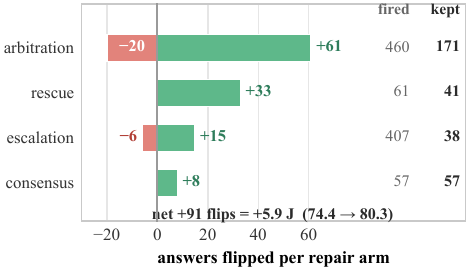}
\caption{Per-arm flip ledger of the unpruned repair layer on the stabilized reader. Green bars are wrong-to-right flips and red bars right-to-wrong; the right-hand columns reconcile each arm's trigger volume with its gate-accepted outputs, of which the flips are the scoring subset: arbitration sees every open disagreement ($460=30\%$ of 1540) yet swaps 171, and escalation accepts 38 of the 407 retries fired, which produce 220 answerable candidates, 63 of them $\varphi$-restored. The gates cap damage near zero, making the risk asymmetry of Section~3 of the main paper visible.}
\label{fig:ledger}
\end{figure}

Figure~\ref{fig:ledger} itemizes the per-arm flip ledger cited in the main paper's Main Results. Three abstention counts appearing across the paper differ by object: Table~\ref{tab:signals} audits the fact view's 121 abstentions on the pre-stabilization audit run, the stabilized reader abstains on 85 questions, and rescue fires on the 61 of those where the turn view answers at all, the remaining 24 falling to the both-fail tier. Tier error rates throughout score raw pre-gate answers: of the stabilized reader's 243-question both-fail tier, 24 are true abstentions and the rest format-gate failures whose raw text the judge sometimes accepts, which is why the tier errs 64.2\% rather than 100\%. Of the 57 consensus locks, 21 consume a candidate a per-arm gate had rejected; locked answers err at 9\%, in line with the agree tier, so the cross-arm check licenses what the per-arm gate could not.

\section{Answer-Time Cost Ledger}
\label{app:cost}

Table~\ref{tab:cost} prices each configuration in answer-time prompt and completion tokens per question, measured method-side at the API layer. Undirected resampling spends on correct answers, while risk-directed allocation spends where errors live. The main paper cites figures for \dgma{} at 15.5k tokens, the policy card at 12k, and the unpruned configuration with coverage retry enabled at 22.6k from this ledger. The two nearest-neighbor rows re-implement answer-time repair without decorrelation on the stabilized reader: gap-directed retries fan out wherever any precondition fails and re-read the fact view alone (EviMem-style), and a reranker tuned on the citation reward of \citet{tan2025rmm} re-orders the fact pool before one re-read (RMM-style); both capture only the single-view retrieval-locatable slice, $+23$ and $+12$ net flips against the layer's $+94$.

\begin{table}[t]
\centering
\small
\setlength{\tabcolsep}{4pt}
\begin{tabular}{lrr}
\toprule
Configuration & Overall $J$ & Tokens/q\\
\midrule
\emph{Readers alone} & & \\
A-Mem & 57.6 & 2.5k\\
RAG & 61.2 & 1.5k\\
Mem0 & 63.2 & 2.5k\\
Session view alone (ours) & 63.4 & 9k\\
Turn view alone (ours) & 66.3 & 4k\\
Memory base (ours) & 72.6 & 7.0k\\
Full-context & 72.7 & 20k$^*$\\
EMem & 73.4 & 3k\\
MemOS & 74.6 & 4k\\
\midrule
\emph{With the repair layer} & & \\
A-Mem + \dgma{} & 64.2 & 11k\\
RAG + \dgma{} & 66.8 & 10k\\
Mem0 + \dgma{} & 70.7 & 11k\\
Full-context + \dgma{} & 77.3 & 28k\\
EMem + \dgma{} & 78.7 & 12k\\
MemOS + \dgma{} & 79.4 & 13k\\
\best{\dgma{} (full, ours)} & \best{80.5} & 15.5k\\
\quad \dgma{} w/ coverage retry & 80.3 & 22.6k\\
Policy card (distilled) & 78.2 & 12k\\
\midrule
\emph{Compute baselines and controls} & & \\
base + self-consistency@5 & 73.9 & 31k\\
stab.\ + gap retries (EviMem-style) & 75.9 & 15k\\
stab.\ + reranker (RMM-style) & 75.2 & 9k\\
Mem0 + self-consistency@5 & 64.4 & 13k\\
Same-view machinery & 75.3 & 13k\\
\bottomrule
\end{tabular}
\caption{Answer-time prompt and completion tokens per question, measured method-side at the API layer. $^*$Estimated from mean conversation length under our formatting. Mem0 meters the same baseline at 26k tokens \citep{chhikara2025mem0}. The standalone turn and session views sit well below the fact view, so the layer's gain is not a stronger second reader in disguise.}
\label{tab:cost}
\end{table}

\section{Re-run Configuration and Judge Details}
\label{app:config}

All Table~1 re-runs use vendor-default ingestion prompts and retrieval settings under pinned versions, with retrieval depth left at each system's default, and builds succeeded on all 10 conversations for every system. The six layered hosts are the re-run systems whose readers expose a programmatic answer-with-citations path in our harness; the remaining six are mediated by opaque pipelines that do not surface citations. The min-normalized overlap counts a short answer contained in a longer one as agreement, the intended behavior for date and entity answers. Our Memobase re-run at 72.0 exceeds the vendor's own published 70.91 for the pinned v0.0.32, with 75.78 published for the later v0.0.37 \citep{memobase2025locomo}. Re-scoring the three strongest re-runs under the stricter rubric preserves the Table~1 ordering, with MemOS at 68.2, Memobase at 66.1, and LightMem at 64.8 against \dgma{} at 73.6. The pinned snapshot is \texttt{gpt-4o-mini-2024-07-18}, the embedding model is \texttt{text-embedding-3-small}, and the baseline package versions include Memobase v0.0.32. LongMemEval numbers use the official October 2024 LongMemEval-S release. Table~\ref{tab:configmap} maps every reported score of our system to its configuration. Same-judge repeatability is bounded by five re-scorings of the frozen \dgma{} answers under the pinned judge, which flip at most 4 individual verdicts between runs, netting at most 3 of them for at most 0.2 points overall. Across the 126 development splits, every load-bearing arm is selected in all 126, while the coverage retry is selected in 11 and is net-negative whenever selected. On LongMemEval the $+5.8$ decomposes into net flips of 1, 3, 3, 3, 17, and 2 over the six question types, summing to 29 of 500, with temporal reasoning supplying 17.

Upon publication, we will release the full experiment harness, configurations, prompts, and analysis scripts under a permissive license allowing free research use.

\section{Human Audit of the Stratifier}
\label{app:audit}

Two annotators scored 120 stratified questions independently, blinded to tier and configuration, with 40 drawn from each tier, and a third adjudicated their 7 disagreements. Both annotators have NLP research experience, questions were drawn with a fixed seed of 17, and raw pre-adjudication agreement is 113 of 120. The adjudicated verdict matches the automated judge on 110 of 120 questions, a rate of 91.7\% with Wilson interval [85.3, 95.4], with per-tier matches of 38, 36, and 36 of 40 for the agree, disagree, and both-fail tiers. The audit also scored the base answers on the same questions, and the layer's net gain on this sample is $+11$ flips under human labels against $+12$ under the judge. Disagreements concentrate on partially correct list answers, the known hard case for binary judging. The tier-balanced sample estimates judge agreement; benchmark-level rates are not extrapolated from it.

\section{The Distilled Policy Card}
\label{app:card}

Table~\ref{tab:card} prints the card. It serializes accepted behavior as trigger--action--verification rules over the tier map of Equation~3 of the main paper. Constants are those of the main paper, and the retry vote uses 3 samples with a 2-of-3 majority. Rules apply top to bottom within each phase of Algorithm~S1---standing output, then retries, then consensus---and within a phase the first matching trigger acts.

The full escalation gate promised in the main paper is the conjunction
\begin{equation*}
\begin{aligned}
\mathrm{accept}(a') \iff\; & \varphi_I(q,E')=1 \,\wedge\, g(a',E')\ge 0.6\\
& \wedge\, \mathrm{vote}_{2/3}(a')\\
& \wedge\, \bigl(\perp_{\mathrm{std}} \,\vee\, \mathrm{Arb}(a_{\mathrm{std}}, a')=a'\bigr),
\end{aligned}
\end{equation*}
where $\mathrm{vote}_{2/3}$ requires 2 of 3 retry samples to agree with $a'$ under the token-overlap match of the main paper, $a_{\mathrm{std}}$ is the standing tier output, $\perp_{\mathrm{std}}$ means no standing answer exists, and $\mathrm{Arb}$ is the evidence-constrained arbiter. A rejected candidate is not discarded but remains available to cross-arm consensus.

\paragraph{Algorithm S1: the serialized firing order.}
\begin{enumerate}
\item Read $(a_f,E_f)$ and $(a_t,E_t)$ from the frozen store and compute the tier $S(q)$ by Equation~3 of the main paper.
\item Take the standing output from the first matching case of Equation~5: agreement keeps $a_f$ and \emph{locks} it against every later step; a fact-side abstention with a turn answer keeps $a_t$ if $g_t\ge 0.5$ and otherwise the abstention; a turn-side abstention keeps $a_f$; open disagreement arbitrates, the challenger also needing $g\ge 0.6$; joint failure takes the session view's candidate as its standing output when it grounds at $g_s\ge 0.5$ and otherwise proceeds with none. The two single-abstention cases refine the disagree tier of Equation~3, and the session case seeds the both-fail tier.
\item Retry overlay, on non-agree questions only: wherever an enabled precondition $\varphi_I(q,E)=0$, fan out queries, re-retrieve, and accept the retry only through the full gate above; a rejected candidate leaves the standing output in place and joins the consensus pool.
\item Cross-arm consensus on non-agree questions: when the session view and a pooled rescue or retry candidate produce matching grounded answers, that answer replaces the standing output; if several pooled candidates match, the highest-grounding one is taken, ties breaking toward inaction.
\end{enumerate} The fan-out that precedes the gate issues 4 reformulated queries directed at the missing item and merges them by reciprocal-rank fusion with constant 60. Distillation reads the card off accumulated label-free traces, keeping a rule when its trigger fired at least 25 times with a verifier acceptance rate above 0.6, the denominator counting the candidates that satisfy the rule's primary verifier conjunct wherever that set is narrower than trigger volume: 41 of the 61 fired for rescue, 171 of 262 grounded challengers (of 460 disagreements) for arbitration, 38 of 63 $\varphi$-restored retries (of 407 fired) for escalation, and 57 of the 57 fired for consensus. The procedure is deterministic given the traces, ties break toward inaction, and the card is frozen after one fit. No judge output enters this step; the only label-consulting steps remain the configuration-time pair stated in the main paper, the Table~\ref{tab:signals} audit and the priced trigger pruning.

\begin{table}[t]
\centering
\small
\setlength{\tabcolsep}{3pt}
\begin{tabular}{p{2.6cm}p{2.4cm}p{2.6cm}}
\toprule
Trigger & Action & Verifier\\
\midrule
format gate fails & treat as abstention & none\\
$a_f\simeq a_t$ & keep $a_f$, lock & none, terminal\\
$\perp_f\wedge\neg\perp_t$ & propose $a_t$ & $g_t\ge 0.5$\\
$\neg\perp_f\wedge\perp_t$ & keep $a_f$ & none\\
\disagree{} & arbitrate on cited evidence & challenger needs $g\ge 0.6$\\
$\perp_f\wedge\perp_t$ & seed with session candidate & $g_s\ge 0.5$\\
when-q, no dated evidence & date-directed retry & full gate: $\varphi$ $\wedge$ $g\ge 0.6$ $\wedge$ vote $\wedge$ Arb\\
entity absent from pool & entity-directed retry & full gate, as above\\
coverage unmet & flag only & trigger disabled\\
outside arms match, grounded & lock consensus answer & match $\wedge$ $g\ge 0.6$\\
rejected retry & keep as consensus candidate & none\\
otherwise & keep tier output & none\\
\bottomrule
\end{tabular}
\caption{The distilled policy card, about a dozen trigger--action--verification rules plus the tier map. It always reads the fact--turn pair the tier map consumes; the session view and retries fire selectively, placing its 12k answer-time cost between the pair alone and full \dgma{}.}
\label{tab:card}
\end{table}

\begin{table*}[t]
\centering
\footnotesize
\setlength{\tabcolsep}{1.5pt}
\begin{tabular}{lrrrrr}
\toprule
Dataset / reader & Shares & \agree{} & \disagree{} & \bothfail{} & $r_{ft}$\\
\midrule
LoCoMo / ours & 54/30/16 & 14.5$\pm$3.0 & 27.4$\pm$5.1 & 70.9$\pm$7.1 & 0.21\\
LoCoMo / ours, stabilized & 54/30/16 & 13.4$\pm$3.0 & 27.3$\pm$5.1 & 64.2$\pm$7.6 & 0.21\\
LoCoMo / ours, rebuilt & 49/32/19 & 11.0$\pm$3.1 & 26.8$\pm$5.3 & 61.3$\pm$7.4 & 0.22\\
LME / ours & 55/28/17 & 13.7$\pm$5.1 & 26.6$\pm$9.2 & 67.9$\pm$12.4 & 0.24\\
LoCoMo / MemOS & 50/34/16 & 13.1$\pm$3.0 & 25.0$\pm$4.6 & 64.6$\pm$7.5 & 0.23\\
LoCoMo / Mem0 & 47/33/20 & 19.7$\pm$3.6 & 36.2$\pm$5.2 & 77.8$\pm$5.8 & 0.26\\
LoCoMo / EMem & 51/31/18 & 15.5$\pm$3.2 & 27.0$\pm$5.2 & 57.5$\pm$7.4 & 0.29\\
LoCoMo / Full-context & 50/32/18 & 18.0$\pm$3.3 & 28.0$\pm$5.0 & 52.0$\pm$7.6 & 0.34\\
LoCoMo / RAG & 42/36/22 & 27.0$\pm$3.7 & 39.0$\pm$5.3 & 61.0$\pm$7.0 & 0.38\\
LoCoMo / A-Mem & 40/38/22 & 30.0$\pm$3.9 & 42.0$\pm$5.4 & 65.5$\pm$6.8 & 0.40\\
\bottomrule
\end{tabular}
\caption{Tier shares in percent, per-tier error rates in percent with 95\% cluster-bootstrap half-widths (conversation-level on LoCoMo, question-level on LongMemEval), and fact--turn error correlation $r_{ft}$, all measured from existing traces. The tier ordering holds in every row, and the share-weighted tier errors recover each reader's base error rate to within rounding; the rebuilt-store and stabilized rows weight to their own bases, both 25.6.}
\label{tab:tiers}
\end{table*}

\section{Prompts}
\label{app:prompts}

This appendix reproduces the deployed prompt texts verbatim from the run harness; em dashes are set as ASCII double hyphens, and \texttt{\{braced\}} slots mark runtime interpolation. The answering prompt below is the system prompt shared by all three views, with the evidence block formatted per view as atomic facts, dialogue windows, or whole sessions. The answer is returned through a forced \texttt{submit\_answer} tool call carrying the answer string, the cited evidence ids, and a confidence in $[0,1]$; abstention is the literal string \texttt{Information not found}. The instruction tying answer length to the short gold format follows the answer-format convention of public LoCoMo harnesses,\footnote{E.g., the MemOS evaluation prompt instructs that ``the answer should be less than 5--6 words'' (\url{https://github.com/MemTensor/MemOS}, \texttt{evaluation/scripts/locomo/prompts.py}). Our prompt additionally requires evidence-only answering and permits abstention.} and the prompt is frozen and shared verbatim by the three views and both benchmarks, so all view contrasts and repair deltas are measured under a fixed prompt. The absolute rows of Table~1 compare full systems, each answering through its own harness prompt.

{\footnotesize\begin{verbatim}
# Answer Generation Skill

Use this skill to answer a memory question
from a supplied answer context.

## Goal

Generate a concise final answer using only
the supplied answer context. The context
is produced by deterministic Python
formatting over retrieved facts, turn
text, and graph hints.

## Required Tool

You must call `submit_answer`. Do not
return the final answer as plain text.

Call `submit_answer` with:

- `answer`: the concise final answer.
- `used_fact_ids`: fact ids from the
  answer context that support the answer.
- `confidence`: a number from 0 to 1.

For `Information not found`, use
`used_fact_ids=[]`.

## Rules

- Use only the supplied answer context.
  Do not use outside knowledge.
- Treat `Evidence` and `Turn` lines as
  source material. Do not rewrite or
  invent evidence.
- Prefer direct `Fact` lines when they
  answer the question.
- For factual questions, give only the
  shortest exact answer -- a name, item,
  date, short noun phrase, or
  comma-separated list -- with no
  restatement of the question, no
  explanation, and no extra words. The
  grader compares against a short gold
  answer, so brevity and using the
  context's own wording matter.
- For multi-hop questions, connect facts
  that share entities, times, or graph
  hints.
- For temporal questions, prefer explicit
  dates, durations, and time terms in the
  context over conversation ordering.
- For yes/no questions, answer with `Yes`
  or `No` first, then a short reason if
  needed.
- For hypothetical or inferential
  questions (`would X...`, `is X likely
  to...`, `would X be considered...`), do
  not affirm just because the context has
  related positive evidence. First look
  in the context for evidence that
  CONTRADICTS a `Yes` -- the person's
  actual stated goals, preferences, or
  negative experiences -- and weigh both
  sides before deciding. Distinguish
  supporting a group from being a member
  of it, enjoying something from pursuing
  it as a career, and a bad past
  experience from wanting to repeat it.
  Give the better-supported conclusion
  (often `Likely yes` or `Likely no`)
  with a one-clause reason from the
  context.
- For list questions, return a
  comma-separated list.
- If the answer is not supported by the
  context, answer exactly:
  `Information not found`.

## Output

Submit only through `submit_answer`. Do
not include citations, reasoning steps,
JSON, or markdown in the `answer` field.
\end{verbatim}}

The turn and session views read raw excerpts rather than extracted facts and each append one mode section to this shared prompt.

{\footnotesize\begin{verbatim}
## Raw-Conversation Mode

The numbered context items are raw
conversation excerpts (with
`[dia_id on date]` headers), NOT
extracted facts. Rules for this mode:
- Quote concrete specifics from the
  excerpts (names, items,
  `[Image: ...]` captions).
- Dates: each excerpt header carries the
  session date. Resolve relative times
  ('yesterday', 'last Saturday') against
  that session date and answer with the
  explicit date when the question asks
  WHEN.
- The speaker before the colon is the
  person talking; attribute statements
  to the right person.
\end{verbatim}}

{\footnotesize\begin{verbatim}
## Full-Session Mode

Each numbered context item is one
COMPLETE conversation session with its
date in the header. Read the whole
session(s):
- Resolve pronouns and references across
  turns within the session.
- For list questions, scan the entire
  session and include every supported
  item.
- Resolve relative times ('yesterday',
  'last week') against the session date;
  give explicit dates for WHEN questions.
- Attribute statements to the correct
  speaker.
\end{verbatim}}

The arbiter sees only the question, the two candidate answers, and evidence lines for each candidate --- the facts the incumbent cited and the challenger's retrieved excerpts --- with no full context, stated confidence, or style cues. A TIE verdict keeps the incumbent.

{\footnotesize\begin{verbatim}
Two independent memory systems answered
the same question. Based ONLY on the
evidence below, decide which candidate's
CONTENT is better supported. Ignore
wording and length. If both contain the
same core answer, reply TIE.
Question: {question}
Evidence from system A (extracted facts):
{fact lines of candidate A}
Evidence from system B (raw conversation
excerpts):
{excerpt lines of candidate B}
Candidate A: {answer A}
Candidate B: {answer B}
Reply with exactly one letter (A or B) or
TIE, then a short reason.
\end{verbatim}}

The escalation gate, the session-view consensus pass, and the symmetrized re-arbitration use compact variants of the same instruction with identical constraints: evidence-only, wording- and length-blind, and TIE on a shared core answer.

The retry fan-out prompt is selected by the triggering signal. Each variant asks for four short reformulations, one per line; the missing terms themselves are additionally appended verbatim as fallback queries, and all resulting rankings are merged with the original ranking by reciprocal-rank fusion.

{\footnotesize\begin{verbatim}
[abstain]
A memory search failed to answer a
question (the assistant said 'Information
not found'). These question words were
missing from everything retrieved:
{missing}. The memory stores short facts
extracted from a casual chat, so the
answer is probably phrased differently.
Question: {q}
Write 4 short, diverse search queries
(one per line, no numbering) likely to
find the answer: cover synonyms/
paraphrases of the missing words, the
underlying event, and any people
involved.

[date]
A memory search must find WHEN something
happened, but the facts it retrieved
carry no dates.
Question: {q}
Write 4 short, diverse search queries
(one per line, no numbering) that would
find the DATED memory of this event:
describe the event in different words,
drop the 'when' (search the event
itself), and include likely activity
words.

[entity]
A memory search retrieved nothing
mentioning: {missing}.
Question: {q}
Write 4 short, diverse search queries
(one per line, no numbering) targeting
those names specifically: pair each name
with the question topic, and add
paraphrases (nicknames, roles, related
activities).

[coverage]
A memory search for this question
retrieved facts that never mention:
{missing}.
Question: {q}
Write 4 short, diverse search queries
(one per line, no numbering) that target
those missing words and their synonyms/
paraphrases so the relevant memories
surface.
\end{verbatim}}

Re-answering over the merged pool appends a policy-matched mode section to the shared answering prompt.

{\footnotesize\begin{verbatim}
[abstain]
## Re-read Mode (a previous attempt
answered 'Information not found')

The answer is likely present but phrased
differently than the question. Re-read
ALL numbered facts carefully, including
low-ranked ones: look for paraphrases,
partial matches, image captions
(`[Image: ...]`), and facts about the
same event in other words. Prefer a short
grounded answer over giving up. Only
answer exactly `Information not found`
if, after this careful re-read, nothing
plausibly answers.

[date]
## Date Mode (this question asks WHEN)

Prefer facts whose text carries an
explicit date (`@ 20 May 2023` /
`[time: ...]`). If several facts describe
the same event, use the dated variant. If
the Turn text has only a relative time
('last Saturday'), find a dated fact of
the same event. Answer with the explicit
date/time (e.g. `7 May 2023`), not a
relative phrase.

[entity]
## Name Focus Mode

The question names specific people/
things. Base the answer on facts that
actually mention them (or clear
references to them). If the retrieved
facts genuinely never cover the named
entity, answer `Information not found`.

[coverage]
## Term Focus Mode

Pay special attention to facts mentioning
the question's key words or close
paraphrases of them. Ground the answer in
those facts.
\end{verbatim}}

The stricter continuous rubric used for judge robustness scores each answer on a continuous $0$--$1$ scale through a forced \texttt{submit\_judgement} tool call, and reported stricter-rubric aggregates are mean scores scaled to $0$--$100$. 

{\footnotesize\begin{verbatim}
# Answer Judge Skill

Use this skill to grade a generated
answer against a gold answer.

## Goal

Score semantic correctness on a
continuous scale from 0.0 to 1.0. Follow
a strict evidence-first rubric with an LLM
judge: exact wording is not required, but
the generated answer must preserve the
key entities, facts, time periods, and
relationships from the gold answer.

## Required Tool

You must call `submit_judgement`. Do not
return the score as plain text.

Call `submit_judgement` with:

- `score`: a float from 0.0 to 1.0.
- `reasoning`: one concise sentence
  explaining the score.

## Rubric

- `1.0`: Perfect match; all key
  information is present and semantically
  equivalent.
- `0.8`: Mostly correct; main point is
  right with minor missing detail.
- `0.6`: Partially correct; some key
  information is present but incomplete.
- `0.4`: Related but misses important
  information.
- `0.2`: Barely related.
- `0.0`: Wrong, unsupported, or
  contradicts the gold answer.

For time-related questions, accept
equivalent date formats and close
relative time references when they refer
to the same period.

## Output

Submit only through `submit_judgement`.
\end{verbatim}}

\section{Constants and Retrieval Settings}
\label{app:hyper}

Table~\ref{tab:hyper} collects every constant in one place. All values are read from the deployed harness. Operational definitions accompany them: the format gate rejects an answer that is empty after normalization, exceeds 25 content tokens, or restates the question without adding one; dates match structurally after parsing to day precision, and lists match element-wise under the same overlap rule with order ignored; $W(\cdot)$ lowercases, strips punctuation and stopwords, and applies no stemming; question proper names come from capitalization patterns plus per-conversation alias lists; and the coverage precondition requires every question content word to appear somewhere in the pooled evidence.

\begin{table}[ht]
\centering
\footnotesize
\setlength{\tabcolsep}{1.5pt}
\begin{tabular}{llr}
\toprule
Constant & Where used & Value\\
\midrule
answer overlap $\mathrm{ov}$ & match $a\simeq a'$ & 0.6\\
rescue grounding $g_t$ & rescue gate & 0.5\\
session standing $g_s$ & both-fail seed & 0.5\\
challenger grounding $g$ & arbitration, retry & 0.6\\
retry vote & escalation gate & 2-of-3\\
fan-out queries & escalation & 4\\
RRF constant & retry merge & 60\\
fact view depth $k_f$ & retrieval & 12 facts\\
turn view depth $k_t$ & retrieval & 8 windows\\
window size $W$ & turn view & 3 turns\\
session view depth $k_s$ & retrieval & 2 sessions\\
embedding & \multicolumn{2}{r}{text-embedding-3-small}\\
lexical weight & hybrid fusion & 0.4\\
temperature & answering, arbitration & 0\\
temperature & resampling, retries & 0.7\\
distillation & fire/accept/vote & 25/0.6/3\\
$\Lambda$ admissibility band & act only outside & $[0.5,2]$\\
\bottomrule
\end{tabular}
\caption{All constants of the system. Gate constants are round numbers fixed before evaluation and never swept, as the main paper states. Resampling-based signals and baselines share one sampling temperature.}
\label{tab:hyper}
\end{table}

\begin{table}[ht]
\centering
\footnotesize
\setlength{\tabcolsep}{2pt}
\begin{tabular}{llll}
\toprule
Configuration & Triggers & Selection source & $J$\\
\midrule
\dgma{} full, pruned & coverage retry off & dev ledger & 80.5\\
Unpruned & every trigger on & none & 80.3\\
Two-fold held-out & refit per fold & other fold only & 80.3\\
Policy card & card rules only & distilled traces & 78.2\\
\bottomrule
\end{tabular}
\caption{Configuration map for every reported \dgma{} configuration on LoCoMo. The unpruned row uses no label-informed selection, and the held-out row never selects on the fold it reports.}
\label{tab:configmap}
\end{table}

\section{Verifier Audit}
\label{app:verifiers}

Table~\ref{tab:verifiers} audits each deployed verifier where it acts, completing the Table~\ref{tab:signals} catalog: the candidates in its acting subpopulation, the accepted count, the judged error of accepted outputs, the error the rejected candidates would have introduced had they been accepted, and the likelihood ratio of acceptance for wrong against right candidates. Labels enter only this post-hoc audit, never the gates, and every deployed verifier sits outside the admissibility band within its subpopulation. On LongMemEval the audit transfers directionally: accepted rescue candidates err 22\%, accepted challengers 29\%, and accepted retries 38\%, each well below its subpopulation base.

\begin{table}[ht]
\centering
\footnotesize
\setlength{\tabcolsep}{2.5pt}
\begin{tabular}{lrrrrr}
\toprule
Verifier & cand. & acc. & err(acc.) & err(rej.) & $\Lambda$\\
\midrule
rescue $g_t\ge 0.5$ & 61 & 41 & 19.5\% & 65\% & 0.46\\
challenger $g\ge 0.6$ $\wedge$ Arb & 460 & 171 & 26\% & 61\% & 0.39\\
retry full gate & 220 & 38 & 29\% & 52\% & 0.44\\
consensus (rejected pool) & 202 & 21 & 10\% & 59\% & 0.09\\
\bottomrule
\end{tabular}
\caption{Deployed verifiers audited in their acting subpopulations on the frozen LoCoMo run. err(rej.)\ is the judged error the rejected candidates would have introduced if accepted; $\Lambda$ is the acceptance likelihood ratio for wrong against right candidates, protective when far below 1. The consensus row audits the gate-rejected candidate pool its matches draw from; its remaining locks reinforce already-standing outputs. Counts reconcile with the flip ledger of Figure~S8. Small-sample 95\% intervals ([0.26,0.81], [0.29,0.52], [0.23,0.84], [0.02,0.38]) cross the band edge for rescue and retry, whose licenses therefore rest on the protective direction and the ablation prices of Table~3, not the band alone.}
\label{tab:verifiers}
\end{table}

\section{Content-Editing Operators}
\label{app:editing}

The dilution-wall contrast of the main paper tests three label-free, evidence-grounded editing operators at full scale against the same base reader. \emph{Detail re-extraction} takes every turn flagged by the both-fail tier, re-ingests it under a finer extraction prompt, and adds the recovered facts to the store, scoring $-3.8$. \emph{Targeted fact addition} fires where the entity or date precondition is unmet, writes the single missing atomic fact extracted from the raw log into the store, and scores $-3.5$. \emph{Faithful rewriting} paraphrases stored facts toward question-style phrasing to improve retrievability without changing content, and scores $-3.9$. All three pass their local checks on the flagged questions, and all three lose at full scale because each write enters the shared retrieval pool and displaces facts that were answering other questions. The additive operator had shown $+6.9$ on one conversation before collapsing at scale, the predicted signature of displacement cost invisible to the answer-local checks the operators pass.

\section{Worked Examples from the Frozen Run}
\label{app:examples}

One verbatim trace per standing repair arm, drawn from the frozen LoCoMo run and identified by question id so each can be checked against the reported benchmark instance; consensus locks reuse these arms' candidates and add no separate reading. Long excerpts are trimmed at \texttt{[...]}; nothing else is edited. Gold answers are shown for the reader only and were never visible to any mechanism; the correctness labels in parentheses come from the post-hoc judge.

\emph{Rescue.} The fact view retrieves twelve dog-related facts, including a name for a \emph{different} dog, but none naming the cousin's dog, and abstains rather than guessing --- the designed outcome of citation-constrained reading. The turn view retrieves the naming window, and the grounded candidate replaces the abstention.

{\footnotesize\begin{verbatim}
conv-47:qa:149 (category 4)
Q: What is the name of John's cousin's
   dog?
Gold: Luna

Fact view: retrieved facts include
  John | wants | a dog
  the pup | is named | Ned
  John | has not gotten | a dog
-> none attributes a name to the
   cousin's dog; the view abstains:
   "Information not found"

Turn view: cited window turn_D31:21
  John: [...] By the way, here is my
  cousin's dog. | James: This pup is so
  adorable! What's their name? | John:
  [Image: a photo of two people standing
  in front of a giant head] Their name
  is Luna.
-> answer "Luna", grounding 1.0 >= 0.5

Final: "Luna" (base reader judged 0,
final judged 1)
\end{verbatim}}

\emph{Arbitration.} Extraction consolidated the birthday concert into one dated fact but lost the performer, so the fact view answers with a restatement. The turn view's cited window names the performer, the challenger grounds at $1.0\ge 0.6$, and the arbiter replaces the incumbent.

{\footnotesize\begin{verbatim}
conv-26:qa:121 (category 4)
Q: Who performed at the concert at
   Melanie's daughter's birthday?
Gold: Matt Patterson

Fact view (incumbent), cited fact:
  Melanie | celebrated | my daughter's
  birthday with a concert surrounded by
  music, joy and the warm summer breeze
  @ 13 August 2023
-> answer "Melanie celebrated her
   daughter's birthday with a concert
   on 13 August 2023."

Turn view (challenger), cited window
turn_D11:3:
  Caroline: [Image: a photo of a poster
  for a concert with a picture of a
  man] [...] What concert was it? |
  Melanie: Thanks, Caroline! It was
  Matt Patterson [...]
-> answer "Matt Patterson",
   grounding 1.0 >= 0.6

Arbiter: "B -- Candidate B directly
names the performer, Matt Patterson,
who is the answer to the question about
who performed at the concert. Candidate
A provides context about the birthday
celebration but does not specify the
performer."

Final: "Matt Patterson" (base 0,
final 1)
\end{verbatim}}

\emph{Escalation.} A when-question's standing output cites no dated evidence, so the date precondition fires. The fan-out is the original question plus four reformulations. The store's time-absolute fact for the asked-for decision carries the session date, the retry's vote is unanimous, its answer date is supported by the merged evidence, and the retried answer wins arbitration.

{\footnotesize\begin{verbatim}
conv-49:qa:59 (category 2)
Q: When did Sam and his friend decide
   to try kayaking?
Gold: October 14, 2023

Session-view candidate (both-fail tier):
"Sam and his friend decided to try
kayaking now."
-> when-question without dated
   evidence: precondition fires

Fan-out queries:
  When did Sam and his friend decide to
  try kayaking?
  When did Sam and his buddy choose to
  go kayaking?
  What date did Sam and his friend plan
  their kayaking trip?
  When did Sam and his friend make the
  decision to try kayaking together?
  At what point did Sam and his
  companion decide to engage in
  kayaking?

Store's time-absolute fact for this
decision:
  Sam and my mate | are going to try |
  kayaking on the lake
extracted from turn D13:10 in the
session of 14 October 2023 ("Thanks for
the idea, my mate and I are just around
the corner from kayaking on the lake,
we're going to try that now!")

Retry: "14 October 2023", vote 3/3,
grounding 1.0, date-support gate passed

Arbiter: "B: 14 October 2023 --
Candidate B provides a specific date
when Sam and his friend decided to try
kayaking, which directly answers the
question. Candidate A's response is
vague and does not specify the time."

Final: "14 October 2023" (base 0,
final 1)
\end{verbatim}}

\end{document}